\documentclass{article}
\PassOptionsToPackage{authoryear}{natbib}
\usepackage[preprint,main]{neurips_2026}
\usepackage[english]{babel}
\usepackage{scalerel,stackengine}
\usepackage{tikz}
\usetikzlibrary{positioning, decorations.pathreplacing, arrows.meta}
\usetikzlibrary{arrows.meta, patterns, backgrounds, decorations.pathreplacing}
 
\RequirePackage{amsthm,amsmath,amsfonts,amssymb,float, bm, mathtools,multirow}
\RequirePackage[colorlinks,citecolor=blue,urlcolor=blue]{hyperref}
\RequirePackage{graphicx}
\usepackage{microtype}
\usepackage{algorithm}
\usepackage{algpseudocode}
\usepackage{amsmath,amssymb}
\usepackage{subcaption}
\usepackage{inconsolata}
\usepackage{graphicx}
\usepackage{placeins}
\usepackage{caption}
\usepackage{float} 
\usepackage{xcolor}
\newcommand{\appendixref}[1]{\href{https://openreview.net/forum?id=OXHtCTuaLv}{#1}}
\hypersetup{
  linkcolor=black,
  pdftitle={Minimax-Optimal Transformer Classification for Functional Data with a Dense-Sparse Phase Transition},
  pdfauthor={Shuoyang Wang, Yidan Tian, and Guanqun Cao}
}

\usepackage{booktabs}
\usepackage{pifont}
\newcommand{\cmark}{\ding{51}}
\newcommand{\xmark}{\ding{55}}
\usepackage{enumitem}
 \DeclareMathOperator*{\Pro}{\mathbb{P}}

\DeclareMathOperator*{\argmin}{arg\,min}
\newcommand{\TableWidth}{0.94\textwidth}

\newtheorem{theorem}{Theorem}[section]

\newtheorem{Remark}[theorem]{Remark}

\newtheorem{Assumption}{Assumption}

\newtheorem{definition}{Definition}

\DeclareMathOperator*{\E}{\mathbb{E}}

\title{Minimax-Optimal Transformer Classification for Functional Data with a Dense-Sparse Phase Transition}

\author{%
{Shuoyang Wang}\\
{University of Louisville}\\
{Louisville, KY 40208, USA}\\
{\texttt{shuoyang.wang@louisville.edu}}
\And
{Yidan Tian}\\
{Michigan State University}\\
{East Lansing, MI 48824, USA}\\
{\texttt{tianyid1@msu.edu}}
\And
{Guanqun Cao}\\
{Michigan State University}\\
{East Lansing, MI 48824, USA}\\
{\texttt{caoguanq@msu.edu}}
}

\begin{document}

\maketitle
 
\begin{abstract}
   Despite the remarkable empirical success of transformer models in natural language processing, their theoretical foundations for functional data classification remain largely unexplored. This paper takes a first step toward closing this gap by developing a rigorous statistical framework for transformer-based functional classifiers.  We show that a transformer architecture with an expanding attention window in the latent representation attains minimax-optimal excess-risk rates up to logarithmic factors in infinite-dimensional functional classification, without relying on conventional dimension-reduction procedures. Our analysis further reveals a dense-to-sparse phase transition: when the sampling frequency exceeds a critical threshold relative to the sample size, the proposed classifier achieves the optimal dense-observation rate. Otherwise, we precisely characterize the degradation in convergence under sparse sampling. Extensive simulations and real-data experiments support the theory and demonstrate that transformers provide a competitive and theoretically justified approach to functional classification.
\end{abstract}

\section{Introduction}

Functional data analysis (FDA) studies data arising from random functions or 
curves and has become increasingly important in applications such as growth 
trajectories, wearable-device signals, and brain and medical imaging 
\citep{Wang:etal:16}. Let $\left\{\left( Y_i, {X_i(\bm{s})},\bm s\in\mathcal{S}\right)\right\}_{i=1}^n$ denote labeled functional observations, 
where $X_i:\mathcal S\to\mathbb R,$ $Y_i\in\{-1,1\},$ $\mathcal S\subset [0,1]^q,$ and $q\in\mathbb{N}^+$.
The goal of \emph{functional classification} is to learn a decision rule that 
accurately predicts the label of a new functional input. This problem is 
statistically challenging because the predictor is intrinsically 
infinite-dimensional and, in practice, is often observed only through discrete 
and possibly sparse measurements.

A large body of work on functional classification is built around functional 
principal component analysis (FPCA) and related dimension-reduction techniques 
\citep{Shin:08,Delaigle:etal:12,Delaigle:Hall:12,Delaigle:Hall:13,
Galeano:etal:15,Dai:etal:17,Berrendero:etal:18,Park:etal:20,adrover2004globally}.
See \citet{Wang:etal:23review} for a comprehensive review.
These methods are effective when the classification signal concentrates in a 
small number of leading functional components. They become fundamentally restrictive, however, when the Bayes decision boundary depends on complex nonlinear structure, localized variation, or diffuse contributions distributed across \emph{infinitely many} functional directions, a situation that arises naturally in high-resolution imaging, dense EEG recordings, and longitudinal biomarker data.
Recent deep-learning approaches have broadened the scope of FDA, especially for 
multi-dimensional functional inputs, and have begun to establish rigorous 
statistical guarantees \citep{wang:etal:23}.
In particular, \citet{wang:etal:23} developed the functional deep neural network 
(FDNN) and established minimax excess-risk theory for multidimensional functional 
classification in the densely observed regime.
Their analysis, however, rests on a \emph{finite truncation assumption}: the decision boundary is assumed to depend on only finitely many functional projection scores, thereby effectively reducing the problem to a finite-dimensional one and introducing a tuning parameter, namely the truncation level, that must be specified in advance.

In many scientific applications this assumption is too strong.
The Bayes decision boundary may aggregate information from infinitely many 
functional directions, {with gradually decaying contributions.} This motivates the following open question:
\emph{Can one construct a classifier for functional data that operates on an infinite-dimensional latent representation, accommodates Bayes decision boundaries depending on infinitely many latent directions, and still attains minimax-optimal excess-risk guarantees under both dense and sparse regimes?}

We answer this question affirmatively through a \textbf{functional transformer 
(FT) classifier} based on the self-attention mechanism 
\citep{vaswani2017attention}. The FT architecture is well suited to this problem for three related reasons.  First, the self-attention module provides a data-adaptive mechanism for aggregating information across the latent representation. Second, by operating on an infinite-dimensional latent representation, the FT framework can accommodate Bayes decision boundaries that depend on infinitely many latent directions under regular decay. Third, the learned attention and readout weights allow the model to assign heterogeneous importance across latent directions.
While recent work has begun to study transformers with infinite-dimensional inputs 
for sequence-to-sequence \emph{regression} \citep{takakura2023approximation}, the 
statistical theory for transformer-based \emph{functional classification} remains 
essentially undeveloped.

\paragraph{Related work.}
The closest work at the intersection of transformers and functional data is 
SAND \citep{hong2024sand}, which introduces a self-attention architecture for 
functional data \emph{imputation} with approximation-theoretic network-size 
guarantees. Imputation and classification are fundamentally different statistical 
tasks, and SAND provides no excess-risk theory.
Neural Operator Flows \citep{shi2024universal} extend transformers to 
infinite-dimensional functional \emph{regression} via operator learning, but do 
not address classification or phase transitions under discrete sampling.
On the theoretical side, \citet{akyurek2022learning} established that 
transformers can implement regression algorithms in context with 
near-optimal predictive risk. Our paper
provides the analogous minimax theory for \emph{classification} with functional
inputs, including a phase-transition analysis that is absent from all prior
transformer theory.
At the architecture level, \citet{Heinrichs:etal:23} proposed shift-invariant 
functional neural networks for EEG classification, and \citet{Boschi:etal:24} 
developed a feature-selection algorithm for high-dimensional 
longitudinal functional data. Neither establishes minimax excess-risk guarantees 
or addresses infinite-dimensional nonparametric decision boundaries.
The FDNN classifier of \citet{wang:etal:23} is the closest statistical 
predecessor: it achieves minimax optimality in the dense regime, but under a 
finite truncation assumption and without theory for sparse observations. Table~\ref{tab:novelty_comparison} summarizes the key gap.
\emph{The present paper is the first to establish near-sharp minimax excess-risk 
theory for transformer-based functional classification under both dense and sparse 
regimes, within a framework with an infinite-dimensional latent representation.}

\begin{table}[t]
\centering
\caption{Comparison with related work.  Our FT classifier is the only method in the table with minimax guarantees in both the dense and sparse observation regimes.} %
\label{tab:novelty_comparison}
\resizebox{\textwidth}{!}{%
\begin{tabular}{lcccc}
\toprule
\textbf{Method} 
  & \textbf{Nonparametric} 
  & \textbf{Functional} 
  & \textbf{Minimax} 
  & \textbf{Minimax} \\
  & \textbf{setting} 
  & \textbf{classification} 
  & \textbf{(dense)} 
  & \textbf{(sparse)} \\
\midrule
Classic functional classifiers (see details in \citet{Wang:etal:23review})
  & \xmark & \cmark & \xmark & \xmark \\
Transformer regression \citep{takakura2023approximation}
  & \cmark & \xmark & \xmark & \xmark \\
FDNN \citep{wang:etal:23}
  & \cmark & \cmark & \cmark & \xmark \\
\textbf{Proposed FT classifier (ours)}
  & \cmark & \cmark & \cmark & \cmark \\
\bottomrule
\end{tabular}%
}
\end{table}

\paragraph{Contributions.}
The main contributions of this paper are as follows.
\begin{itemize}[leftmargin=*, itemsep=4pt]
\item \textbf{Transformer-based framework for functional classification in an infinite-dimensional nonparametric setting.}
We introduce a functional transformer classifier for binary classification with functional inputs. Our framework is designed for infinite-dimensional nonparametric classification problems in which the Bayes decision boundary may depend on infinitely many functional directions. This moves beyond existing theory based on finitely many functional projection scores and provides a flexible mechanism for capturing  {multiscale dependence across an infinite-dimensional latent representation, with interaction range increasing through the architecture class.}

\item \textbf{Near-sharp minimax excess-risk theory.}
    {We establish architecture-independent minimax lower bounds for functional classification with an infinite-sequence posterior and show that the proposed FT classifier attains these bounds up to logarithmic factors.} These results provide, to our knowledge, the first rigorous minimax theory for transformer-based classification with functional inputs, and they show that self-attention can achieve near-optimal statistical performance in infinite-dimensional functional classification problems.

\item \textbf{Minimax dense-to-sparse phase transition for functional classification.}
    We characterize how the number of measurements per subject, \(m\), governs the attainable excess-risk rate. When \(m\) is sufficiently large relative to the sample size \(n\), the classifier attains the same minimax rate as in the fully observed regime. {When \(m\) is smaller, we quantify the unavoidable excess risk induced by discrete observation.} This yields a unified minimax theory covering both dense and sparse functional observations, as illustrated in Figure~\ref{fig:phasetransition}.

\end{itemize}

\subsection*{Notation and mathematical conventions}

For a matrix $\bm A$, let $\bm A_{j:}$ and $\bm A_{:j}$ denote its $j$th row 
and column, respectively.
For $N\in\mathbb{N}^+$, write $[N]=\{1,\ldots,N\}$.
Let $\mathbb{N}_0^\infty = \bigcup_{d=1}^\infty \mathbb{N}_0^d$ denote the 
set of infinite sequences with finitely many nonzero terms, where 
$\mathbb{N}_0^d = \{(l_1,\ldots,l_d,0,0,\ldots): l_j\in\mathbb{N},\,j\le d\}$.
For positive sequences $\{a_n\}$ and $\{b_n\}$, write $a_n\lesssim b_n$ if 
$a_n/b_n \le c$ for some universal constant $c$ and all large $n$, and 
$a_n\asymp b_n$ if $a_n\lesssim b_n\lesssim a_n$.
We write $\|\cdot\|_\infty$ for the maximum-entry norm of a matrix or vector, 
$\|\cdot\|_0$ for the number of nonzero entries, $\|\cdot\|$ for the $\ell_2$ 
vector norm, and $\|\cdot\|_2$ for the $L^2$ function norm.
For $f_1,f_2\in L^2(\mathcal S)$ observed on a regular grid 
$\{\bm s_1,\ldots,\bm s_m\}\subset\mathcal S$ with mesh tending to zero, the 
empirical inner product is
$\langle f_1,f_2\rangle_m := \frac{1}{m}\sum_{\ell=1}^m 
f_1(\bm s_\ell)f_2(\bm s_\ell),$
which converges to $\langle f_1,f_2\rangle = \int_{\mathcal S} f_1 f_2\,d\bm s$ as $m\to\infty$. Define $\sigma_s$ by $\sigma_s(x)={1}/{\left(1+e^{-x}\right)}, x\in\mathbb{R}.$

\section{Functional transformer classifier}

We draw i.i.d. samples $\left\{\left( Y_i, {X_i(\bm{s})},\bm s\in\mathcal{S}\right)\right\}_{i=1}^n$ from $Q$, 
where $Q$ is the joint distribution function. For any generic classifier \(\widehat{C}\), the {\it excess misclassification risk} is assessed by 
  $\mathcal{E}_{Q}(\widehat{C})
  \equiv\E\Bigl[R_{Q}(\widehat{C})-R_{Q}(C^{Q\ast})\Bigr]$,
where \(R_{Q}(\widehat{C})=\Pro_{{Q}} \left(\widehat{C}(X)\neq Y\right)\) and \(C^{Q\ast}\) denotes the Bayes classifier, such that
\[
C^{Q\ast}\!\bigl(X(\bm{s})\bigr)=
\begin{cases}
  1, &\Pro\!\bigl(Y^Q=1 \mid X^Q(\bm{s})\bigr)\ge
        \Pro\!\bigl(Y^Q=-1 \mid X^Q(\bm{s})\bigr),\\
 -1, &\text{otherwise}.
\end{cases}
\]
The goal is to construct a classifier that minimizes the worst-case excess risk
over a nonparametric class $\mathcal Q$ of joint distributions. See
Section~\ref{sec:minimax} for the precise definition. 

\subsection{Architecture}

\begin{figure}[h]
    \centering
\includegraphics[width=\textwidth]{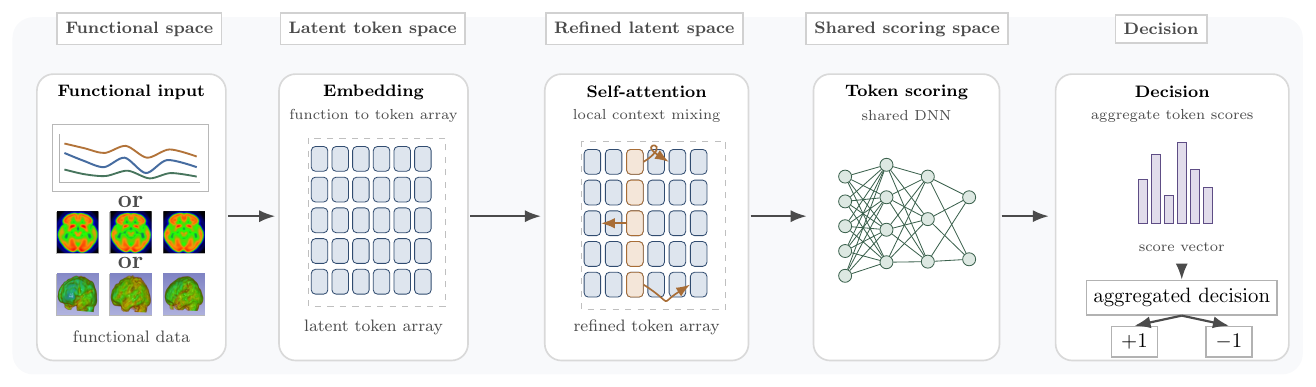}
    \caption{Schematic illustration of the proposed functional transformer (FT) classifier.}%
    \label{fig:ft_architecture}
\end{figure}

We introduce the FT classifier through three building blocks assembled in
sequence: a \emph{functional embedding layer} that converts a discretely
observed function into an infinite-dimensional latent token sequence, a
\emph{self-attention layer} that refines the tokens by capturing long-range
interactions across the sequence, and a \emph{sparse neural network} that maps
each refined token to a scalar score. A weighted readout then aggregates the
scores into a final classification decision. The full pipeline is illustrated in
Figure~\ref{fig:ft_architecture}.  The proposed architecture is designed to address two primary challenges in functional classification: the infinite-dimensional nature of functional inputs, necessitating a structured embedding into a latent domain, and the presence of complex multiscale interactions, requiring an attention-based aggregation mechanism followed by flexible nonlinear modeling.

\paragraph{Neural network class.}
First, we introduce the sparse neural network class $\mathcal{NN}\left(L,P,S,B \right)$.
Let $\sigma$ denote the rectified linear unit (ReLU) activation function, defined as
$\sigma(x)=(x)_+$ for $x\in\mathbb{R}$.
For any two real vectors $\bm{u}=(u_1,\ldots,u_w)^\top$ and
$\bm{v}=(v_1,\ldots,v_w)^\top$, define the shifted activation function
$\sigma_{\bm{v}}(\bm{u})=(\sigma(u_1-v_1),\ldots,\sigma(u_w-v_w))^\top$.
A feedforward neural network with depth $L\in\mathbb{N}^+$ and width $P\in\mathbb{N}^+$
is defined as
\begin{equation} \label{EQ:f}
g(\bm x) = \mathbf{W}_L\sigma_{\bm{V}_L} \mathbf{W}_{L-1}\sigma_{\bm{V}_{L-1}}
\ldots \mathbf{W}_2\sigma_{\bm{V}_2} \mathbf{W}_1\bm x,
\end{equation}
where for $l\in\left[ L\right]$, $\mathbf{W}_l\in\mathbb{R}^{p_{l+1}\times p_{l}}$
are weight matrices and $\bm{V}_l\in\mathbb{R}^{p_l}$ are shift vectors, with
$\max_{\ell\in\left[ L\right]}p_\ell\leq P$. The \emph{sparse neural network class} is
\begin{eqnarray*}
\mathcal{NN}(L, {P},  S, B)
&=&\left\{ g \text{ in } (\ref{EQ:f}) :
\sum_{l=1}^{L} \| \mathbf{W}_{l}\|_0+ \| \mathbf{V}_{l}\|_0 \leq S, \max_{1\le l\le L}
\left(\| \mathbf{W}_{l}\|_{\infty}\vee \|\mathbf{V}_{l}\|_{\infty}\right)\le B\right\},
\end{eqnarray*}
where $S$ controls the total number of nonzero parameters and $B$ bounds their magnitude.

\paragraph{Self-attention layer class.}
The self-attention layer is designed to model interactions within the latent
representation of a functional observation. In contrast to standard feedforward
layers, which act coordinatewise across representation indices, self-attention
performs an adaptive, data-driven aggregation across indices.  {This mechanism permits adaptive interaction across latent indices while remaining analytically tractable.}
Let $\bar\sigma_s(\cdot)$ denote the softmax map applied to a finite-dimensional vector.
Fix an embedding dimension $d\in\mathbb N^+$. For any
$\bm Z=(\bm Z_{:1},\bm Z_{:2},\ldots)\in\mathbb R^{d\times\infty}$ and window size
$U\in\mathbb N^+$, define the local window around index $j$ by
$\bm Z_{[j-U:j+U]}
:=
\big(\bm Z_{:j-U},\ldots,\bm Z_{:j+U}\big)\in\mathbb R^{d\times(2U+1)}$,
with the natural modification near boundaries when applicable. {The window is defined over latent indices. Under the architecture scaling in Assumptions~\appendixref{4} and~\appendixref{5} of the \href{https://openreview.net/forum?id=OXHtCTuaLv}{full paper\textquotesingle s appendix}, $U$ increases with the target approximation accuracy and depends jointly on sample size and sampling frequency in the discretely observed regime. This expanding interaction range yields the near-sharp excess-risk bounds in Section~\ref{sec:minimax}.} A multi-head
self-attention layer $t:\mathbb R^{d\times\infty}\to\mathbb R^{d\times\infty}$
with $H\in\mathbb N^+$ heads is defined columnwise by
\begin{equation}\label{eq:transformer}
t(\bm Z)_{:j}
=
\bm Z_{:j}
+\sum_{h=1}^H
V_h\,\bm Z_{[j-U:j+U]}\,
\bar\sigma_s\!\Big(
\big(K_h\bm Z_{[j-U:j+U]}\big)^\top
\big(Q_h \bm Z_{:j}\big)
\Big),
\qquad j\in\mathbb N^+,
\end{equation}
where, for each head $h\in[H]$, the matrices $Q_h\in\mathbb R^{d'\times d}$ and
$K_h\in\mathbb R^{d'\times d}$ are the \emph{query} and \emph{key} transforms,
respectively, and $V_h\in\mathbb R^{d\times d}$ is the \emph{value} transform,
with $d'\le d$. The residual connection
$\bm Z_{:j}$ promotes stability and facilitates approximation of near-identity
mappings.
The class of self-attention layers is defined as
\[
\mathcal A(U,D,H,B)
=
\Big\{
t(\cdot)\ \text{of the form \eqref{eq:transformer}}:\ 
d\le D,\ 
\max_{h\in[H]}
\big(
\|K_h\|_\infty \vee \|Q_h\|_\infty \vee \|V_h\|_\infty
\big)\le B
\Big\}.
\]

\paragraph{Functional embedding layer.}
While the functional observation $X(\bm s)$ is defined on the
physical domain $\bm s\in\mathcal S$, the transformer operates on a sequence indexed by
representation order. The embedding layer maps the function
from the physical domain into a latent representation domain that encodes global and
multi-resolution characteristics of $X$, while preserving linear structure and enabling
controlled complexity.

Given an orthonormal basis
$\{\phi_j\}_{j\ge1}$ of $L^2(\mathcal S)$, it maps
$X\in L^2(\mathcal S)$ to an infinite token matrix
$e(X)\in\mathbb R^{d\times\infty}$ in two stages:
$e_1(X)_j = \sigma_s\!\bigl(\langle X,\phi_j\rangle\bigr),
e_2(\bm z)_{:j} = \bm a\,z_j + \bm E_{:j},$
$\bm a\in\mathbb R^d$, $\bm E\in\mathbb R^{d\times\infty}$, $d\le D$,
and $\|\bm a\|_\infty\vee\|\bm E\|_\infty\le B$.
The logistic activation maps the unbounded projection scores
\(\langle X,\phi_j\rangle\in\mathbb R\) onto \((0,1)\), providing a
canonically bounded infinite-dimensional representation without altering the
relative ordering of the scores.
The composed map \(e=e_2\circ e_1: L^2(\mathcal S)\to\mathbb R^{d\times\infty}\)
forms the input to the self-attention layer. In practice, the classifier is
trained on the discretized observation
$X^{(m)}=\bigl(X(\bm s_1),\ldots,X(\bm s_m)\bigr)\in\mathbb R^m,$
and the implementation of \(\mathcal T\) is obtained by replacing
the population inner product \(\langle \cdot,\cdot\rangle\) in the embedding
layer with its empirical counterpart \(\langle \cdot,\cdot\rangle_m\). 

\noindent\textbf{Functional transformer class.}
The embedding layer, self-attention module, and sparse neural network are integrated to define the functional transformer class, a construction that proceeds in two primary stages. First, a token-wise nonlinear scoring function is applied to the latent tokens refined by the self-attention mechanism. Second, a weighted readout operator aggregates the resulting infinite sequence, mapping the functional representation into a final scalar decision score.

Let $t\in\mathcal A(U,D,H,B)$ be a self-attention layer
acting on the latent representation.
For any
$g\in\mathcal{NN}(L,P,S,B)$ with $g:\mathbb R^{d}\to\mathbb R$, define the
token-wise score map
\[
F : L^2(\mathcal S)\to \mathbb R^\infty,
\qquad
F\big(X(\bm s)\big)
:=
\Big(
g\big((t\circ e)(X)_{:1}\big),\,
g\big((t\circ e)(X)_{:2}\big),\,
\ldots
\Big),
\]
that is, $g$ is applied \emph{column-wise} to the output of $t\circ e$, where
$(t\circ e)(X)_{:j}\in\mathbb R^{d}$ denotes the $j$th latent token after
attention. This step produces an infinite sequence of real-valued scores indexed
by the latent representation order.

To obtain a scalar decision score, we apply a weighted readout to $F(X)$. Let
$\bm w=(w_j)_{j\ge1}\in\mathbb R^\infty$ and $v\in\mathbb R$, and define
\[
f: L^2(\mathcal S)\to \mathbb R,
\qquad
f\big(X(\bm s)\big)
:=
\sum_{j=1}^\infty \omega_j\,F_j\big(X(\bm s)\big) + \nu,\quad \max_{j\in\mathbb{N}^+} |\omega_j|\vee \nu \leq B,
\]
whenever the series is well defined. 
 Here $F_j(X)$ denotes the $j$th coordinate of
$F(X)$. The induced classifier is then given by
$C(X)=\mathrm{sign}\{f(X)\}$.
We denote the resulting hypothesis class of decision functions as $\mathcal{T}(L, P, S, B, U, D, H)$, hereafter abbreviated as $\mathcal{T}$. The class $\mathcal T$ is defined through an infinite-dimensional latent
representation at the population level. In practice, the readout is truncated
to the first $J$ tokens, for relatively large $J$.
 {The computational truncation $J$ is a sieve parameter for approximating the infinite-dimensional readout. With $J$ retained tokens, $U\ge J-1$ recovers full attention.} 
\paragraph{Classification.} Given training data $\{(Y_i,X_i(\bm s))\}_{i=1}^n$, we fit the FT classifier
by minimizing the empirical hinge loss, which is convex and well-suited to
binary classification under the margin condition in Assumption~\ref{A1}
\citep{Steinwart:Christmann:08}:
$\widehat f_{\mathrm{hinge}}
= \argmin_{f\in\mathcal T}
  \frac{1}{n}\sum_{i=1}^n\max\!\bigl(1-Y_i f(X_i(\bm s)),\,0\bigr).$
The \textbf{FT classifier} is then
$\widehat C^{\mathrm{FT}}(X(\bm s))
=\mathbb{I}\!\bigl\{\widehat f_{\mathrm{hinge}}(X(\bm s))\ge0\bigr\}
-\mathbb{I}\!\bigl\{\widehat f_{\mathrm{hinge}}(X(\bm s))<0\bigr\}.$
Algorithm \appendixref{1} in the Appendix summarizes the practical training procedure of the proposed FT classifier. Starting from the functional representation, the algorithm applies the embedding map, local multi-head self-attention, token-wise nonlinear scoring, and a weighted readout to produce the decision score, and then optimizes the empirical hinge loss by backpropagation. To keep the presentation concise in the main text, we only provide the core training pipeline here. 

\section{Minimax excess-risk theory}\label{sec:minimax}
 The key task is to show that $\widehat C^{\mathrm{FT}}$ attains the
\emph{minimax excess misclassification risk}, which is defined as
$\sup_{Q\in\mathcal Q}\mathcal E_Q(\widehat C)
\;\asymp\;
\inf_{\widetilde C}\sup_{Q\in\mathcal Q}\mathcal E_Q(\widetilde C),$
where $\mathcal Q$ is a nonparametric class defined below and the infimum is
over all measurable classifiers trained on fully observed $X(\bm s)$.
We study the minimax excess-risk behavior of the proposed FT classifier over an infinite-dimensional nonparametric classification class. {The theory depends on three quantities. The margin parameter $\alpha$ measures classification difficulty near the Bayes boundary, and the effective smoothness index $\beta^\ast$ quantifies the complexity of the decision boundary. For discretely observed data, the sampling frequency $m$ determines the reconstruction accuracy of the functional covariate.}

\paragraph{Function class.} Define the posterior class probability as
$\eta(X(\bm s)) = \Pro\left(Y=1|X(\bm s) \right)$, and the feature map
\[
\mathcal{G}: L^2\!\left([0,1]^q\right)\to \left[ 0, 1\right]^\infty, 
\qquad 
\mathcal{G}(X):=\big(\sigma_s\left(\langle X,\phi_\ell\rangle\right)\big)_{\ell\in\mathbb{N}^+},
\]
which is measurable embedding onto its range. 
To model infinite-dimensional nonparametric decision boundaries, we assume that the posterior class probability factors through the latent representation \(\mathcal{G}(X)\). Specifically, let
\[
\widetilde{\mathcal{F}}_{\gamma}
:=
\left\{
g: L^2\!\left([0,1]^q\right)\to [0,1]
\,:\,
\exists\, f\in\mathcal{F}_\gamma,\ \ \text{s.t.}\ g(X)=f\big(\mathcal{G}(X)\big),\ \ \forall\, X\in L^2\!\left([0,1]^q\right)
\right\},
\]
where $\mathcal{F}_\gamma$ is a $\gamma$-smooth function space defined in Definition \appendixref{2} in the Appendix. Intuitively, any decision rule for functional data induces a decision boundary on the infinite sequence space associated with the latent representation of the underlying functional input. We impose two assumptions on $\eta\in\widetilde{\mathcal{F}}_{\gamma}$.

\begin{Assumption}(\textit{Functional margin condition})\label{A1} 
    There exist constants $c_0>0$ and $\alpha\geq 0$, such that 
$$\Pro\left(\left|\eta(X) - 1/2 \right| \le x\right)\le c_0x^{\alpha}, \qquad \forall x>0, \qquad X\in L^2(\mathcal S).$$
\end{Assumption}

\begin{Assumption}(\textit{Regularly varying $\gamma$-smoothness})
\label{A2}
Let $\eta\in \widetilde{\mathcal{F}}_\gamma$, where $\mathcal{F}_\gamma$ is a
$\gamma$-smooth function space with coordinate-wise smoothness parameters
$\bm\beta=(\beta_1,\beta_2,\ldots)^\intercal$ and $\beta_j\in\mathbb{R}^+$ for
all $j\in\mathbb{N}^+$. Let  \((\bar{\beta}_j)_{j\ge1}\) denote the nondecreasing rearrangement of \((\beta_j)_{j\ge1}\). For \(\bm w=(w_j)_{j\in\mathbb{N}^+}\in\mathbb{N}_0^\infty\), assume that there exist constants
$0<c_-<c_+<\infty$, such that one of the following two regimes
holds.

(i) \textit{Mixed smoothness.}
\(
\gamma(\bm w)=\sum_{j\ge 1}\beta_j w_j
\), 
$c_-\, j^{\theta}\ \le\ \beta_{j}\ \le\ c_+\, j^{\theta}, \forall  j\in\mathbb{N}^+, \theta>0$.
 
(ii) \textit{Anisotropic smoothness.}
\(
\gamma(\bm w)=\max_{j\ge 1}\{\beta_j w_j\}
\),
$c_-\, j^{\theta}\ \le\ \bar\beta_{j}\ \le\ c_+\, j^{\theta}, \forall  j\in\mathbb{N}^+,  \theta>1$.
\end{Assumption}
Assumption~\ref{A1} extends the traditional margin condition
\citep{Tsybakov:04} to functional inputs, with larger $\alpha$ indicating an
easier problem. {Assumption~\ref{A2} allows the decision boundary to depend on infinitely many latent directions, with complexity governed by coordinate-wise smoothness and its growth across indices.} The inverse smoothness index is defined by
$\beta^\ast=\bar\beta_1$ for mixed smoothness and
$\beta^\ast=\bigl(\sum_{j\ge1}\bar\beta_j^{-1}\bigr)^{-1}$ for anisotropic
smoothness.

\subsection{Fully observed functional data}
We first consider the fully observed regime, in which the functional covariate is available without discretization error ($m=\infty$). Let
$\mathcal{Q} = \left\{{Q} : \pi\in\left(0, 1\right), \eta \text{ satisfies both Assumptions  \ref{A1} and  \ref{A2}}\right\}$, where $\pi = \Pro\left(Y_i=1 \right)$ is the prior distribution. Define $\underline{r^2_n} =  n^{-\frac{(\alpha+1)\beta^\ast}{(\alpha+2)\beta^\ast+1}}$ and $r_n^2 = \underline{r^2_n}\left(\log n\right)^{(1+2/\theta+4/\theta^\ast)(\alpha+1)/(\alpha+2+1/\beta^\ast)}$. 
The following theorem gives the minimax lower bound over \(\mathcal Q\) and shows that the upper bound can be achieved by the proposed FT classifier up to a logarithmic factor.  {The architecture parameters are allowed to scale with the target approximation level. See Assumption \appendixref{4} in the Appendix.}
\begin{theorem}[Dense regime]\label{Lower bound}
    Under Assumptions \ref{A1} and \ref{A2}, there exists a universal constant $c_1>0$, such that 
 $$\inf_{\widetilde{C}}\sup_{{Q} \in \mathcal{Q}} \mathcal{E}_Q(\widetilde{C})\geq c_1\underline{r^2_n}.$$
 Additionally, if the hypothesis class \(\mathcal T\) satisfies Assumption \appendixref{4} in the Appendix, there exists a universal constant $c_2>0$, such that %
 $$\sup_{{Q} \in \mathcal{Q}} \mathcal{E}_Q(\widehat{C}^{\textit{FT}})\le c_2r_n^2.$$
\end{theorem}

\begin{Remark}[Rate interpretation]
The gap between $\underline r_n^2$ and $r_n^2$ is purely logarithmic, so
$\widehat C^{\mathrm{FT}}$ is minimax optimal up to a $\log n$ factor. The polynomial decay rate is governed by the interaction between the margin parameter \(\alpha\) and the effective smoothness index \(\beta^\ast\). {This result allows the Bayes decision boundary to depend on infinitely many latent directions.} The minimax-optimal rate \(\underline{r}_n^2\) admits an interpretation analogous to that in \citet{wang:etal:23}: it is governed by the interaction between an effective smoothness term and an effective dimensionality term. In particular, larger effective smoothness relative to dimension corresponds to lower intrinsic complexity of the decision boundary and hence a faster minimax rate.
 
\end{Remark}

\subsection{Discretely observed functional data and phase transition}
In practice, functional covariates are observed only on a finite grid. We therefore extend the analysis to discretely observed functional data, where each trajectory is sampled at \(m\) design points. The resulting statistical performance depends on how \(m\) scales relative to the sample size \(n\). We assume the functional covariate $X_i(\bm{s})$ is observed at $\bm{s}_j = j/m$ for $j=1, \ldots, m$, representing an evenly spaced grid on $[0, 1]^q$. Let $\bm{X}_i^{(m)} = \bigl(X_i(\bm{s}_1), \ldots, X_i(\bm{s}_m)\bigr)$ denote the discretized observations for $i \in [n]$. Accordingly, in the discretely observed regime, the FT classifier is implemented
through the empirical projection scores induced by \(\langle\cdot,\cdot\rangle_m\),
while the resulting excess-risk bound is analyzed relative to the population
classifier defined on the underlying functional input \(X(\bm s)\). To model the regularity of discretely observed functional covariates and to control the reconstruction error induced by finite sampling, we introduce the Besov-type smoothness class $\mathcal S^\tau$.
\begin{definition}[Besov-type Smoothness class $\mathcal S^\tau$]
\label{def:Stau_unified}
Let $q\ge1$, $\tau>0$, and $M>0$.
Let $\{\varphi_{j,k}\}_{j\ge0,\,k\in\mathcal K_j}$ be a compactly supported orthonormal wavelet basis of
$L^2([0,1]^q)$ with regularity strictly larger than $\tau$.
Define the Besov-type ball
$\mathcal{S}^\tau\equiv\mathcal S^\tau(M)
:=
\left\{
X\in L^2([0,1]^q):
\sup_{j\ge0}
2^{j\tau}
\left(
\sum_{k\in\mathcal K_j}
\bigl|\langle X,\varphi_{j,k}\rangle\bigr|^2
\right)^{1/2}
\le M
\right\}$. 
\end{definition}

Next, over the smoothness class $\mathcal S^\tau(M)$, we assume the existence of a reconstruction operator that recovers an $L^2([0,1]^q)$ trajectory from sampled functional data with uniformly controlled approximation error. This trajectory-level requirement is standard and is satisfied by many classical presmoothing or reconstruction procedures \citep{MallatWavelet,BrennerScottFEM}.
\begin{Assumption}[Reconstruction operator]\label{A4}
There exists a measurable reconstruction operator
$\mathcal O_m:\mathbb R^m\to L^2([0,1]^q)$ and a constant $C>0$ independent of $m$
such that
\[
\sup_{x\in\mathcal S^{\tau}}
\Bigl\|x-\mathcal O_m\bigl(x(\bm s_1),\ldots,x(\bm s_m)\bigr)\Bigr\|_{2}
\le C\, m^{-\tau}.
\]
\end{Assumption}

The following theorem establishes the minimax convergence rates under finite sampling frequency.
\begin{theorem}[Sparse-to-dense phase transition]\label{Lower bound discrete}
   Suppose $X\in\mathcal S^{\tau}\subset L^2([0,1]^q)$. %
   Under Assumptions \ref{A1} and \ref{A2}, there exists a universal constant $c_3>0$, such that 
 $$\inf_{\widetilde{C}_m}\sup_{{Q} \in \mathcal{Q}} \mathcal{E}_Q(\widetilde{C}_m)\geq c_3\left(\underline{r^2_n} + m^{-\tau(\alpha+1)}\right),$$
 where $\widetilde{C}_m$ is any generic classifier constructed by $\left\{\left(Y_i, \bm{X}_i^{(m)}, X_i\in\mathcal{S}^r \right)\right\}_{i=1}^n$.
 Additionally, if Assumption \ref{A4} holds and the hypothesis class $\mathcal{T}$ satisfies Assumption \appendixref{5} in the Appendix, there exists a universal constant $c_4>0$, such that the classifier $\widehat{C}^{\textit{FT}}\in\mathcal{T} $ satisfies
 $$\sup_{{Q} \in \mathcal{Q}} \mathcal{E}_Q(\widehat{C}^{\textit{FT}})\le c_4\left(r_n^2  + m^{-\tau(\alpha+1)} \right).$$
\end{theorem}

\begin{Remark}[Phase transition thresholds]\label{remark:phasetransition}
Theorem~\ref{Lower bound discrete} shows that this discretization error is unavoidable and is added to the fully observed minimax rate \(\underline r_n^2\). Balancing these two terms yields the minimax phase-transition threshold
$\underline m^\ast \asymp n^{{1}/{\tau(\alpha+2+1/\beta^\ast)}}.$
Thus, when \(m \gtrsim \underline m^\ast\), the discretization effect is asymptotically negligible and the problem behaves as in the fully observed setting. When \(m \lesssim \underline m^\ast\), the excess risk is dominated by the sampling resolution.

For the FT classifier, balancing \(m^{-\tau(\alpha+1)}\) with \(r_n^2\) gives
$m^\ast \asymp \underline m^\ast (\log n)^{-\delta}$ and 
$\delta=\frac{1+2/\theta+4/\theta^\ast}{\tau(\alpha+2+1/\beta^\ast)}$,
so that
${m^\ast}/{\underline m^\ast} \asymp (\log n)^{-\delta}.$
Thus, the transition threshold for the FT classifier  {differs from the minimax benchmark by a logarithmic factor, so the FT classifier is polynomially optimal but not threshold-sharp in the intermediate regime.}
\end{Remark}

\begin{figure}[!htbp]
    \centering
    \includegraphics[width=0.85\linewidth,trim={0.3cm 0 2.3cm 0},clip]{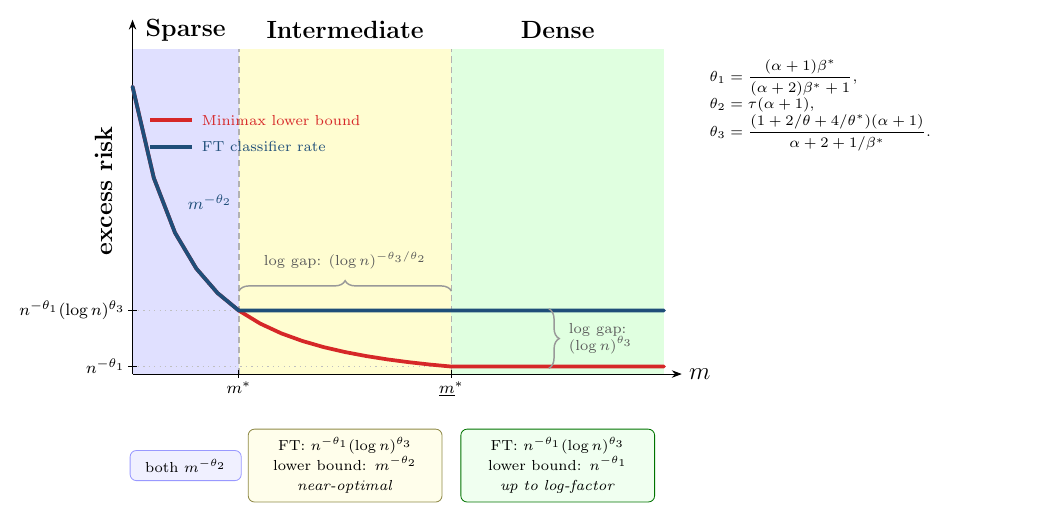}
    \caption{Schematic illustration of the phase transition in excess risk for \textbf{fixed $n$} as $m$ increases. The two transition thresholds are close, and their discrepancy is due only to a $\log n$ factor.}
    \label{fig:phasetransition}
\end{figure}

The phase-transition behavior is summarized in Figure~\ref{fig:phasetransition}. In the \textbf{sparse regime}, where \(m \lesssim m^\ast\), both the minimax lower bound and the FT upper bound are dominated by the discretization term \(m^{-\tau(\alpha+1)}\). In the \textbf{intermediate regime}, where \(m^\ast \lesssim m \lesssim \underline m^\ast\), the minimax lower bound is still governed by discretization, whereas the FT upper bound is already controlled by \(r_n^2\). In the \textbf{dense regime}, where \(m \gtrsim \underline m^\ast\), discretization becomes negligible and the problem reduces to the fully observed case, so the FT classifier attains the fully observed rate.

\section{Simulation study}\label{SEC:simulation}

We compare the proposed FT classifier with several competitors, including FDNN \citep{wang:etal:23}, the vision transformer (ViT) \citep{dosovitskiy2020image}, and the convolutional neural network (CNN) \citep{lecun1998gradient}. For 1D functional data, we additionally consider the quadratic discriminant classifier (QD) from \citet{Delaigle:Hall:12,Delaigle:Hall:13} and the nonparametric Bayes classifier (NB) from \citet{Dai:etal:17}. We study 1D, 2D, and 3D functional classification under six simulation settings. The full data-generating mechanisms are deferred to Section \appendixref{D} in the Appendix.

In each setting, we generate $n$ training functions and $500$ testing functions for each class, where $n\in\{40,100,200,400\}$ and the training samples are evenly split between the two classes. The reported results are based on $100$ Monte Carlo replications. The 1D, 2D, and 3D functional observations are recorded on grids of size $50$, $30\times 30$, and $20\times 20\times 20$, respectively. We use the Fourier basis for 1D data and tensor-product Fourier bases for 2D and 3D data to extract projection scores. Table \ref{TAB:sim_merged} reports the misclassification rates, with standard errors in parentheses, for all six settings.

{FT attains the lowest misclassification rate in all 1D settings, improving on FDNN, QD and NB. In 2D, FT has the lowest error in three of four sample sizes for DGP3 and two of four for DGP4. In 3D, FT is competitive with ViT and CNN in DGP5 and attains the lowest error at every sample size in DGP6. These results show that FT performs well across the three functional dimensions, with its relative performance varying by setting and sample size.}

\begin{table}[ht]
\centering
\caption{\label{TAB:sim_merged}Misclassification rates (\%) with standard errors in brackets for DGP1 to DGP6}
\resizebox{\TableWidth}{!}{%
\begin{tabular}{lcccc c cccc}
\hline
\multirow{2}{*}{$n$} & \multicolumn{4}{c}{DGP1} && \multicolumn{4}{c}{DGP2} \\
\cline{2-5} \cline{7-10}
& \multicolumn{1}{c}{FT} & \multicolumn{1}{c}{FDNN} & \multicolumn{1}{c}{QD} & \multicolumn{1}{c}{NB}
& & \multicolumn{1}{c}{FT} & \multicolumn{1}{c}{FDNN} & \multicolumn{1}{c}{QD} & \multicolumn{1}{c}{NB} \\
\cline{2-5} \cline{7-10}
40  & \textbf{17.93(0.03)} & \textbf{24.68(0.02)} & 38.58(0.02) & 38.33(0.02) & & \textbf{19.75(0.09)} & \textbf{36.71(0.08)} & 39.99(0.01) & 39.26(0.03) \\
100 & \textbf{16.30(0.02)} & \textbf{22.88(0.02)} & 37.91(0.02) & 41.03(0.02) & & \textbf{12.74(0.05)} & \textbf{32.20(0.07)} & 38.42(0.09) & 40.27(0.03) \\
200 & \textbf{15.87(0.02)} & \textbf{22.05(0.02)} & 37.35(0.02) & 39.92(0.02) & & \textbf{11.86(0.04)} & \textbf{30.39(0.05)} & 42.63(0.02) & 39.84(0.04) \\
400 & \textbf{13.72(0.02)} & \textbf{15.07(0.02)}  & 36.75(0.02) & 38.54(0.02) & & \textbf{9.56(0.01)}  & \textbf{20.40(0.05)} & 43.98(0.09) & 38.51(0.04) \\
\hline
\multirow{2}{*}{$n$} & \multicolumn{4}{c}{DGP3} & & \multicolumn{4}{c}{DGP4} \\
\cline{2-5} \cline{7-10}
& FT & FDNN & ViT & CNN & & FT & FDNN & ViT & CNN \\
\hline
40  & \textbf{16.43(0.03)} & 17.01(0.07) & 20.23(0.03) & \textbf{16.38(0.03)} & & \textbf{13.26(0.02)} & 13.95(0.06) & \textbf{13.61(0.03)} & 14.15(0.03) \\
100 & \textbf{14.41(0.02)} & 14.80(0.06) & 15.67(0.02) & \textbf{14.50(0.02)} & & \textbf{12.97(0.01)} & \textbf{12.73(0.04)} & 13.00(0.02) & 12.99(0.01) \\
200 & \textbf{13.23(0.02)} & \textbf{13.92(0.05)} & 14.38(0.02) & 14.40(0.03) & & \textbf{12.68(0.01)} & 12.71(0.01) & 12.50(0.01) & \textbf{12.47(0.01)} \\
400 & \textbf{12.31(0.01)} & \textbf{12.74(0.04)} & 13.40(0.01) & 13.16(0.02) & & \textbf{12.25(0.01)} & 12.30(0.01) & 12.36(0.01) & \textbf{12.28(0.01)} \\
\hline
\multirow{2}{*}{$n$} & \multicolumn{4}{c}{DGP5} & & \multicolumn{4}{c}{DGP6} \\
\cline{2-5} \cline{7-10}
& FT & FDNN & ViT & CNN & & FT & FDNN & ViT & CNN \\
\hline
40  &\textbf{15.78(0.04)} & 33.85(0.05) &\textbf{15.74(0.05)} & 16.18(0.04) & & \textbf{6.24(0.01)} &\textbf{ 6.34(0.01)} & 8.05(0.03) & 7.63(0.03) \\
100 &\textbf{10.57(0.02)} & 29.45(0.04) &\textbf{10.81(0.03)} & 11.49(0.04) & & \textbf{5.89(0.01)} &\textbf{ 6.02(0.01)} & 6.87(0.02) & 6.23(0.01) \\
200 &\textbf{8.33(0.01)} & 27.71(0.04) & 8.74(0.02) &\textbf{8.14(0.01)} & & \textbf{5.78(0.01)} &\textbf{ 5.98(0.01)} & 6.88(0.02) & 5.79(0.01) \\
400 &\textbf{8.07(0.01)} & 9.11(0.02) & 8.13(0.01) &\textbf{7.92(0.02)} & & \textbf{5.60(0.01)} & 5.74(0.01) & 7.24(0.01) &\textbf{5.61(0.01)} \\
\hline
\end{tabular}%
}
\end{table}

\begingroup
\paragraph{Empirical examination of the phase transition and baseline comparisons.}
To examine the resolution dependence in Theorem~\ref{Lower bound discrete}, we vary the number of design points $m$ over $\{10,20,30,50\}$ in 1D, $\{10^2,20^2,30^2\}$ in 2D, and $\{10^3,15^3,20^3\}$ in 3D. The underlying process is fixed within each DGP, and each method is re-tuned at every resolution. FT has lower error at the highest resolution than at the lowest in $21$ of $24$ comparisons over $n\in\{40,100,200,400\}$. The largest improvements occur in DGP1 and DGP2, while DGP6 is nearly insensitive to resolution. These results are qualitatively consistent with the resolution dependence predicted by the theorem. At $n=400$, FT has the lowest high-resolution error in five of six DGPs, with CNN attaining a lower error in DGP5 ($7.92\%$ versus $8.07\%$). Appendix Tables~\appendixref{5} and~\appendixref{6} report the endpoint results, including FPCA+LDA and FPCA+SVM.

We also examine the choice of representation and attention window. Fourier-score FT has lower mean error than FPCA-score FT in all six DGPs at $n=400$. At each of the $15$ examined truncation levels $J$, the best tested local window has lower mean error than full attention. Appendix Tables~\appendixref{7} and~\appendixref{8} give the corresponding results.
\endgroup

\section{Real data analysis}\label{SEC:realdata}

We further evaluate the proposed FT classifier on three real-data benchmarks representing 1D, 2D, and 3D functional classification. These include a speech recognition benchmark based on log-periodograms, a chest-radiograph dataset for normal versus abnormal classification, and an ADNI PET imaging task for distinguishing Alzheimer's disease (AD) from early mild cognitive impairment (EMCI). The detailed dataset descriptions and preprocessing steps are deferred to Section \appendixref{E} in the Appendix. Table \ref{TAB:real_mis} summarizes the predictive and computational results {under the original tuning configurations. We then report an expanded comparison with FPCA-based baselines and a broader FT validation grid for ADNI.}

The speech benchmark provides the clearest overall advantage for FT. Across all three pairwise phoneme classification tasks, FT attains the lowest misclassification rate. The gain is most visible for \texttt{aa} versus \texttt{ao}, where FT reduces the error from $20.744\%$ for the next best method (FDNN) to $19.130\%$. For \texttt{aa} versus \texttt{iy} and \texttt{ao} versus \texttt{iy}, the classification problem is nearly separable, and FT again achieves the smallest error, improving on the runner-up by $0.183\%$ and $0.173\%$, respectively. In all three comparisons, FT   clearly outperforms the classical 1D competitors QD and NB.

On the chest-radiograph task, FT achieves the best classification accuracy, with a misclassification rate of $22.135\%$, compared with $25.788\%$ for FDNN, $25.404\%$ for ViT, and $26.587\%$ for CNN. Thus, FT improves on the strongest alternative by $3.269$ percentage points. Computationally, FT remains in a similar range to FDNN, requiring $1.088$ minutes and $83.336$ MB on average versus $0.458$ minutes and $18.503$ MB for FDNN, while being substantially more efficient than both ViT and CNN, which require $1.626$ minutes and $1898.058$ MB, and $5.362$ minutes and $3426.210$ MB, respectively.

On the ADNI PET task, CNN attains the lowest misclassification rate at $10.314\%$, while FT is a close second at $11.611\%$. Still, FT markedly outperforms FDNN and ViT, reducing the error by $7.956$ and $4.922$ percentage points, respectively. Moreover, FT is far more efficient than CNN and ViT, requiring only ${0.264}$ minutes and ${87.055}$ MB on average, versus $0.850$ minutes and $308.327$ MB for ViT and $5.267$ minutes and $1866.994$ MB for CNN. Its efficiency is also comparable to that of FDNN, which requires $0.095$ minutes and $19.364$ MB, but FT delivers better accuracy. Thus, although CNN is slightly more accurate on this 3D task, FT offers a substantially better tradeoff between accuracy and computational cost.

Taken together, the real-data experiments reinforce the simulation results. FT performs best on the 1D speech benchmark and the 2D chest-radiograph task, and remains highly competitive on the 3D ADNI task while being substantially more computationally efficient than the image-based baselines.

\begin{table}[h]
\centering
\small
\caption{Real-data misclassification rates (\%, mean with standard error in parentheses). QD and NB are included only for the 1D speech task.}
\label{TAB:real_mis}
\resizebox{\columnwidth}{!}{%
\begin{tabular}{llcccccc}
\toprule
Dataset & Task & FT & FDNN & ViT & CNN & QD & NB \\
\midrule
\multirow{3}{*}{Speech (1D)}
& aa vs ao & \textbf{19.130(0.028)} & 20.744(0.016) & 24.465(0.037) & 23.700(0.025) & 25.402(0.026) & 25.378(0.021) \\
& aa vs iy & \textbf{0.010(0.001)} & 0.193(0.002) & 0.215(0.005) & 0.330(0.004) & 0.288(0.005) & 0.273(0.006) \\
& ao vs iy & \textbf{0.010(0.001)} & 0.183(0.004) & 0.235(0.004) & 0.310(0.004) & 0.578(0.005) & 0.232(0.005) \\
\midrule
Chest radiographs (2D)
& normal vs abnormal & \textbf{22.135(0.019)} & 25.788(0.016) & 25.404(0.017) & 26.587(0.107) & --- & --- \\
\midrule
ADNI PET (3D)
& AD vs EMCI & \textbf{11.611(0.043)} & 19.567(0.078) & 16.533(0.074) & \textbf{10.314(0.043)} & --- & --- \\
\bottomrule
\end{tabular}%
}
\end{table}

\begingroup
\paragraph{Expanded real-data comparison.}
We extend the real-data comparison by adding FPCA+LDA and FPCA+SVM and broadening the FT validation grid for ADNI. The expanded grid was specified before examining the revised test results, with the same training, validation and test protocol. Within each replication, the Fourier truncation, token count, attention window, embedding dimension, number of heads and Transformer layers, and MLP width were selected using validation data. The selected configuration was then evaluated on the held-out test set. As shown in Table~\ref{tab:real_added}, FT attains a mean error of $10.017\%$ on ADNI, a modest improvement of $0.297$ percentage points over CNN. For the two nearly separable speech tasks, FPCA+SVM is the strongest alternative, with FT lower by $0.025$ and $0.075$ percentage points. Appendix Table~\appendixref{9} gives the complete comparison. The runtime and memory measurements above apply to the original FT configuration.
\endgroup

\begin{table}[htbp]
\centering
\caption{{Additional real-data results. Rates are percentages. Parentheses give standard errors. The ADNI FT entry uses the expanded validation grid.}}
\label{tab:real_added}
\begingroup
\small
\setlength{\tabcolsep}{5pt}
\begin{tabular}{lccc}
\toprule
Task & FT & FPCA+LDA & FPCA+SVM\\
\midrule
Speech: aa vs ao & \textbf{19.130 (0.028)} & 25.410 (0.281) & 23.475 (0.260)\\
Speech: aa vs iy & \textbf{0.010 (0.001)} & 0.290 (0.031) & 0.035 (0.013)\\
Speech: ao vs iy & \textbf{0.010 (0.001)} & 0.585 (0.046) & 0.085 (0.020)\\
Chest: normal vs abnormal & \textbf{22.135 (0.019)} & 30.252 (0.327) & 30.412 (0.330)\\
ADNI PET: AD vs EMCI & \textbf{10.017 (0.059)} & 20.600 (0.341) & 16.050 (0.510)\\
\bottomrule
\end{tabular}
\endgroup
\end{table}

\section{Conclusion and limitations}\label{sec:discussion}

We establish a first minimax theory for transformer-based functional classification in an infinite-dimensional nonparametric setting. {The analysis allows the Bayes decision boundary to depend on infinitely many latent directions and establishes a dense-to-sparse phase transition under discrete observation. This transition identifies when sampling frequency limits the attainable excess-risk rate.} Empirically, FT performs strongly across simulations and real-data benchmarks, achieves the best results in most settings, and offers a substantially more favorable computational profile. Limitations include the focus on binary classification, relatively homogeneous functional inputs, and locally structured attention, leaving mixed functional objects and more general observation schemes beyond the scope of this work. Understanding how deeper attention architectures and broader observation settings affect tradeoffs between statistical accuracy and computational cost is an important direction for future study. 

\section*{{Acknowledgments and disclosures}}
{Guanqun Cao's research is partially supported by the National Science Foundation under Grants DMS-2413301, CNS-2319342 and CNS-2319343.}

{\textbf{Competing interests:} The authors declare no competing interests.}

\end{document}